\documentclass[10pt,twocolumn,letterpaper]{article}

\usepackage[pagenumbers]{cvpr} 

\usepackage{xcolor}
\usepackage{booktabs}   
\usepackage{multirow}   
\usepackage{graphicx}
\usepackage[table]{xcolor}
\usepackage{makecell}
\newcommand{\val}[2]{#1$^{\pm#2}$}

\newcommand{\given}{\,|\,}

\newcommand{\methodname}{MotionEVA\xspace}
\definecolor{lightcyan}{rgb}{0.88,0.95,1}

\newcommand{\papertitle}{\methodname: Real-Time Streaming Text-to-Motion Synthesis\\with Empirical Variational Autoencoders}

\renewcommand{\maketitlesupplementary}{%
   \newpage
   \twocolumn[
     \centering
     \Large
     \textbf{\papertitle}\\
     \vspace{0.5em}Supplementary Material \\
     \vspace{1.0em}
   ]
}

\definecolor{cvprblue}{rgb}{0.21,0.49,0.74}
\usepackage[pagebackref,breaklinks,colorlinks,allcolors=cvprblue]{hyperref}

\def\confName{CVPR}
\def\confYear{2027}

\title{\vspace{-8mm}\papertitle\vspace{-2mm}}

\author{
Riku Takahashi$^{1}$ \quad
Ryugo Morita$^{2}$ \quad
Stanislav Frolov$^{2}$ \quad
Brian Bernhard Moser$^{2}$ \\
Ko Watanabe$^{2}$ \quad
Andreas Dengel$^{2}$ \quad
Jinjia Zhou$^{1}$ \quad
Kaede Shiohara$^{3}$ \\[2pt]
{\normalsize
$^{1}$Hosei University \quad
$^{2}$DFKI \quad
$^{3}$The University of Tokyo
}
}

\begin{document}

\twocolumn[{%
\renewcommand\twocolumn[1][]{#1}%
\maketitle

\begin{center}
    \vspace{-6mm}
    \includegraphics[width=\textwidth]{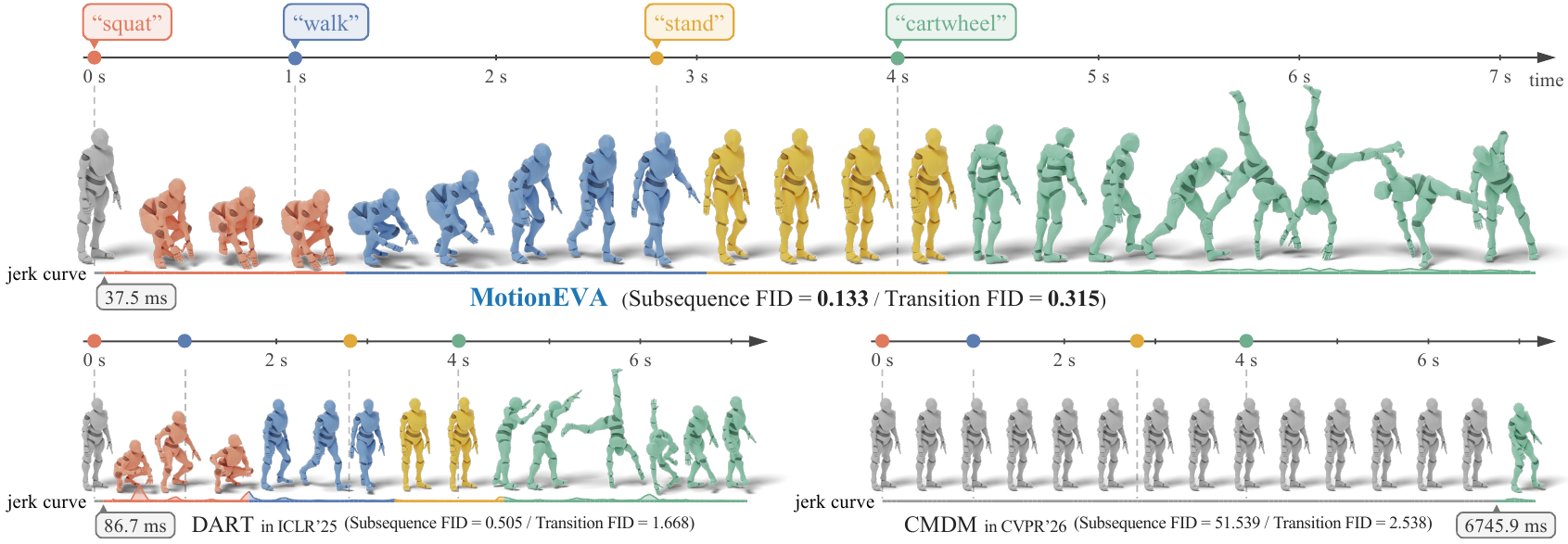}
    \vspace{-6mm}
    \captionof{figure}{\textbf{\methodname} enables real-time online motion generation with high fidelity and faithful responses to switching text prompts.}
    \label{fig:teaser}
\end{center}
}]

\begin{abstract}
Text-driven streaming motion synthesis aims to generate motion sequentially in response to text prompts that arrive over time.
Recent autoregressive diffusion models have shown their impressive capability of producing high-quality motion sequences; however, the iterative denoising process incurs substantial latency, limiting their use in real-time applications.
In this paper, we propose \methodname, a streaming-native text-to-motion synthesis approach.
We introduce a specialized architecture for interactive streaming generation, built on the Empirical Variational Autoencoder.
Moreover, to enable the model to effectively follow sequential text prompts while preserving natural transitions, we introduce a switch token that informs our model of prompt switching and prompt-wise linear guidance that adjusts the effect of classifier-free guidance in the streaming scenario.
Extensive experiments on BABEL and SnapMoGen demonstrate that \methodname achieves the lowest first-frame latency among the evaluated methods while maintaining high motion fidelity. 
More importantly, \methodname achieves the strongest overall performance among the compared methods, under latency-aware online evaluation, where inference delays directly affect motion quality.
Project page: \url{https://highbridge75.github.io/MotionEVAPage}.
\end{abstract}    
\section{Introduction}
\label{sec:intro}
Text-driven streaming human motion generation aims to synthesize motion incrementally in response to sequentially provided text instructions and has the potential for a wide range of applications, such as virtual reality and humanoid robotics.
While offline text-to-motion methods~\cite{chen2023executing,dai2024motionlcm,huang2024stablemofusion,hong2025salad} produce high-quality motions, they typically generate entire sequences bidirectionally from predefined text instructions, limiting their applicability to interactive scenarios.

Autoregressive modeling predicts future motion frames from past context, thereby supporting streaming generation.
In this line of work, dominant approaches~\cite{zhang2023generating,zhong2023attt2m,zou2024parco,lu2025scamo,jiang2023motiongpt,zhang2024motiongpt,zhou2024avatargpt} model categorical motion distributions over quantized motion tokens and generate them autoregressively, as in language models~\cite{radford2018improving,raffel2020exploring,touvron2023llamaopenefficientfoundation}. 
However, quantizing continuous motion introduces approximation errors that can accumulate during autoregressive generation, as noted in~\cite{xiao2025motionstreamer,yu2026causal}.
Moreover, their tokenizers are typically non-causal, so a token cannot be decoded into motion until future tokens are available, which limits their interactivity.
On the other hand, diffusion-based autoregressive methods operate directly in continuous space and handle streaming generation. 
Various designs have been explored in this direction, including diffusion-based motion primitive prediction~\cite{zhao2025dartcontrol}, an autoregressive transformer equipped with a diffusion head~\cite{xiao2025motionstreamer}, and diffusion forcing~\cite{yu2026causal,cai2026flooddiffusion}.
However, since they still inherently rely on iterative denoising for each motion token or chunk of tokens, there is a critical trade-off between latency and motion quality, which makes them unsuitable for real-time applications.
As shown in Fig.~\ref{fig:teaser}, in a real-time streaming scenario where text prompts arrive sequentially, DART~\cite{zhao2025dartcontrol}, a per-token generation method that conditions only on the last few frames, results in noticeable discontinuities between consecutive segments, which appear as spikes in the jerk curve.
Meanwhile, CMDM~\cite{yu2026causal}, a chunk-wise autoregressive diffusion approach that sequentially denoises a chunk of motion, delays the output of the motion corresponding to a new prompt and thus limits interactivity when the prompt changes frequently.

\begin{figure}[t]
\centering
\includegraphics[width=\columnwidth]{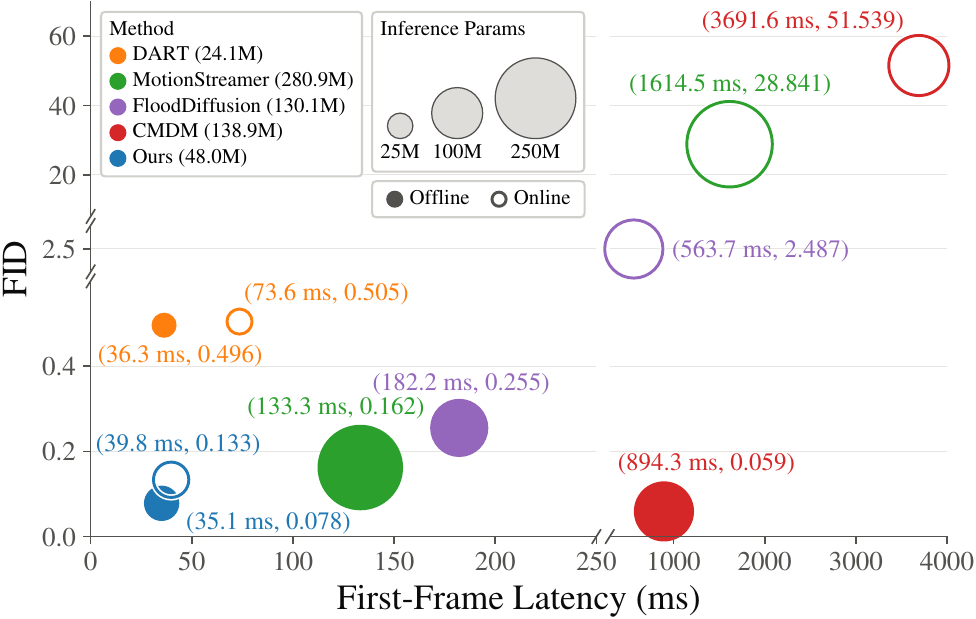}
\caption{\textbf{Generation Quality vs. Latency on BABEL.} First-Frame latency is the elapsed time from the input of a text prompt to the output of the first motion frame, measuring the response speed of a model. Offline and online results are measured on an NVIDIA A100 GPU and an AMD EPYC 7B13 CPU, respectively. Our method is highly efficient and thus well suited to interactive streaming motion generation.}
\label{fig:fid_latency}
\end{figure}

To overcome this latency–quality trade-off, we propose \methodname, a streaming-native generative framework that directly samples continuous motion latents from a learned autoregressive prior, eliminating iterative denoising.
Our approach builds upon the Empirical Variational Autoencoder (EVA)~\cite{shiohara2026empirical}, which learns an autoregressive prior over continuous latents from data within the VAE evidence lower bound~\cite{kingma2013auto} instead of imposing a fixed standard-Gaussian prior, improving the generation quality of VAEs while enabling fast sequence generation.
We adapt the EVA architecture to streaming text-to-motion synthesis by replacing its full-attention encoder with a causal encoder and introducing prompt-wise cross-attention for text conditioning.
To enable faithful responses to changing text instructions while preserving motion continuity, we equip the autoregressive prior with a learnable switch token that explicitly informs the model of prompt switching.
At inference, we further introduce prompt-wise linear guidance, which gradually increases the classifier-free guidance (CFG)~\cite{ho2021classifierfree} scale from the beginning of each prompt, balancing responsiveness to new instructions with smooth motion transitions.
Experiments on BABEL~\cite{BABEL:CVPR:2021} and SnapMoGen~\cite{guo2025snapmogen} demonstrate that \methodname achieves the lowest first-frame latency among the state-of-the-art methods~\cite{zhao2025dartcontrol,xiao2025motionstreamer,cai2026flooddiffusion,yu2026causal} while maintaining high motion fidelity. 
Furthermore, we introduce a latency-aware online evaluation protocol where text prompts arrive at their annotated timestamps and inference delays directly affect the quality of the generated motion.
Under this protocol, \methodname achieves the strongest overall performance among the compared methods, which is summarized in Fig.~\ref{fig:fid_latency}.

\section{Related Work}
\label{sec:related}

\subsection{Offline Motion Generation} 
Offline motion generation assumes that all textual instructions are available in advance or are given one at a time, each after the motion for the preceding instruction is completed.
For a single text, early VAE-based methods generate either the entire motion from a single sequence-level latent~\cite{petrovich2022temos,athanasiou2022teach} or the codes of a motion autoencoder sequentially~\cite{guo2022generating}.
Subsequently, discrete-token methods quantize motion and model categorical distributions over the tokens with either masked transformers~\cite{guo2024momask,pinyoanuntapong2024mmm,pinyoanuntapong2024bamm,li2025lamp,pinyoanuntapong2025maskcontrol} or autoregressive transformers~\cite{zhang2023generating,zhong2023attt2m,zou2024parco,lu2025scamo,jiang2023motiongpt,zhang2024motiongpt,zhou2024avatargpt}.
In parallel, diffusion-based methods model continuous motion distributions directly in motion space~\cite{tevet2023human,zhang2023remodiffuse,karunratanakul2023guided,huang2024stablemofusion,xie2024omnicontrol} or in a latent space for efficiency~\cite{chen2023executing,dai2024motionlcm,zhang2025energymogen,hong2025salad,meng2025rethinking}.
For several texts that change over time, diffusion-based multi-text methods~\cite{shafir2024human,barquero2024seamless} compose per-text segments into a single sequence, while others~\cite{jiang2025causal,nazarenus2026actionplan} sequentially generate the entire motion for each text.
However, they either require the motion length in advance or rely on bidirectional context in the generator or the tokenizer, and thus do not directly support text instructions arriving during generation.

\subsection{Streaming Motion Generation}
Autoregressive diffusion models have been employed for streaming motion generation with time-varying control signals. 
A-MDM~\cite{shi2024interactive} predicts the next pose conditioned on the previous pose, while CAMDM~\cite{chen2024taming} and PRIMAL~\cite{zhang2025primal} generate windows of future motion frames. These methods primarily focus on structured control signals, such as joystick commands and root trajectories.

For text-driven streaming motion generation, DART~\cite{zhao2025dartcontrol} autoregressively predicts short motion segments conditioned on a few preceding frames, and ARDY~\cite{zhao2026autoregressive} generates the next motion segment conditioned on a variable-length history context.  
MotionStreamer~\cite{xiao2025motionstreamer} combines an autoregressive transformer with a diffusion head to predict motion latents. 
FloodDiffusion~\cite{cai2026flooddiffusion} and CMDM~\cite{yu2026causal} perform autoregressive generation based on diffusion forcing~\cite{chen2024diffusion}, jointly denoising a group of latents.

However, these methods are limited in motion quality and interactivity.
Conditioning each segment only on a few preceding frames causes jitter between consecutive segments~\cite{zhao2025dartcontrol}.
Moreover, iterative denoising for every latent accumulates latency~\cite{xiao2025motionstreamer}, while denoising a chunk~\cite{yu2026causal,zhao2026autoregressive} or a sliding window~\cite{cai2026flooddiffusion} of latents delays the response to a new instruction.
In contrast, \methodname learns a switching-informed autoregressive prior that samples each latent without iterative denoising, achieving high-quality and efficient streaming generation.
\section{Method}
\label{sec:method}
\begin{figure*}[t]
  \centering
  \includegraphics[width=\linewidth]{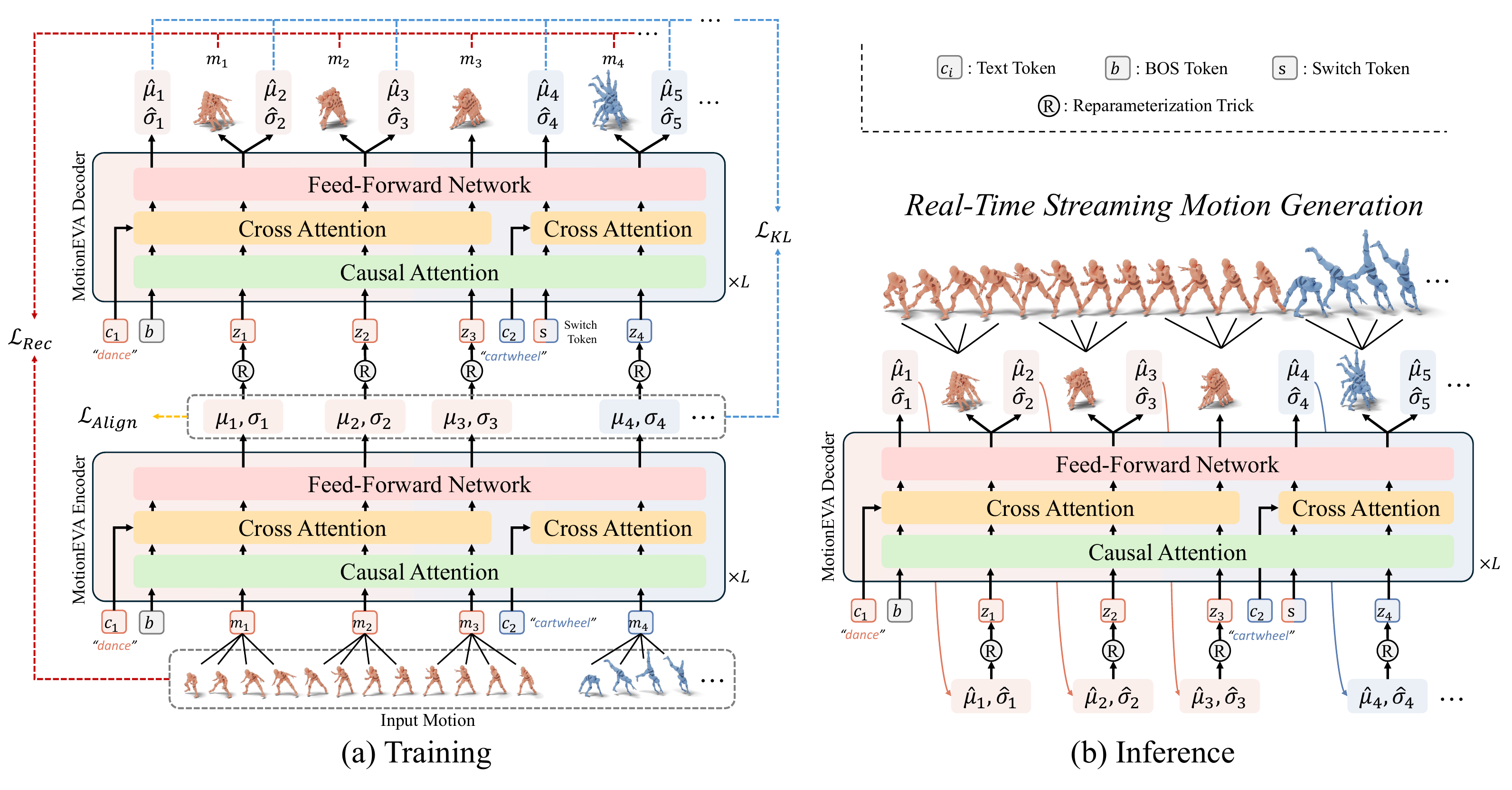}
  \caption{\textbf{Overview of \methodname.} (a) During training, the \methodname encoder learns the posterior distribution while the decoder predicts the next latent prior distribution and reconstructs the original input motion from preceding latents, injecting text conditions via cross-attention.
  (b) During inference, latent variables are autoregressively sampled from the predicted prior distribution and the motions are reconstructed in a streaming manner.}
  \label{fig:overview}
\end{figure*}

We present \methodname, a novel streaming motion generation framework that responds with low latency to text prompts $\{\mathcal{P}_i\}_{i=1}^{I}$ arriving sequentially.
As shown in Fig.~\ref{fig:overview}, \methodname learns a switching-informed prior and samples the latent sequence from it autoregressively while decoding each latent causally, which enables smooth and faithful streaming generation.
We first outline EVA~\cite{shiohara2026empirical} and then describe our extension to text-conditioned motion modeling, the training objective, and the inference strategy.

\subsection{Empirical Variational Autoencoder}
\label{sec:prelim}
Given a data sequence $\{x_t\}_{t=1}^{T}$ with latent variables $\{z_t\}_{t=1}^{T}$, EVA defines an empirical autoregressive prior and a mean-field posterior as follows:
\begin{align}
p(z_{1:T}) &= \prod_{t=1}^{T} p(z_t \given z_{1:t-1}),
\label{eq:eva_prior}\\
q(z_{1:T} \given x_{1:T}) &= \prod_{t=1}^{T} q(z_t \given x_{1:T}),
\label{eq:eva_posterior}
\end{align}
where $p(z_1 \given z_{1:0}) := p(z_1)$ and the posterior is parameterized by a full-attention encoder.
The model is trained by minimizing the negative evidence lower bound:
\begin{equation}
\begin{aligned}
&\mathcal{L} = \sum_{t=1}^{T} \Big(
-\,\mathbb{E}_{q(z_{1:t} \given x_{1:T})}\big[ \log p(x_t \given z_{1:t}) \big] \\
&+ \mathbb{E}_{q(z_{1:t-1} \given x_{1:T})}\big[ D_{\mathrm{KL}}\big(
q(z_t \given x_{1:T}) \,\|\,
p(z_t \given z_{1:t-1}) \big) \big]
\Big),
\end{aligned}
\label{eq:eva_loss}
\end{equation}
where the likelihood $p(x_t \given z_{1:t})$ is parameterized by a causal decoder and $D_{\mathrm{KL}}$ denotes the KL divergence.
This causal formulation allows EVA to generate the current data point and predict the next-latent distribution simultaneously from the same latent context $z_{1:t}$.

\subsection{Causal Motion Encoding}
\label{sec:motion_enc}
We first introduce a transformer-based causal encoder that infers the latent sequence from motion and text, which serves as the approximate posterior.
Whereas the original EVA~\cite{shiohara2026empirical} employs full attention in its encoder (Eq.~\eqref{eq:eva_posterior}), we adopt a causal encoder, which we found better suited to streaming motion generation, as discussed in Sec.~\ref{sec:framework_analysis}.

For a motion sequence $\{x_t\}_{t=1}^{T}$ with $x_t \in \mathbb{R}^{d_x}$, we define a latent sequence $\{z_n\}_{n=1}^{N}$ with $z_n \in \mathbb{R}^{d_z}$ and $N = T/r$, where $r$ is the temporal compression ratio.
We denote the text embeddings of the $i$-th prompt $\mathcal{P}_i$ by $c_i$, and each latent $z_n$ is conditioned on $c_{\pi(n)}$ with $\pi(n) \in \{1, \dots, I\}$ non-decreasing in $n$.

Specifically, the encoder embeds each motion frame with a linear layer and temporally tokenizes the embedded sequence with causal convolutions.
It then processes the tokens through causal transformer layers, where the $n$-th position attends to $c_{\pi(n)}$ via cross-attention.
A linear head then predicts the parameters of a diagonal Gaussian distribution:
\begin{align}
&q_\phi(z_n \given x_{1:rn}, c_{1:\pi(n)})
= \mathcal{N}\big(z_n \,;\, \mu_n, \sigma_n^2\big),
\label{eq:posterior_dist}\\
&\hspace{3.2em}\begin{aligned}
\mu_n
&= \mu_\phi(x_{1:rn}, c_{1:\pi(n)}),
\end{aligned}
\label{eq:posterior_mean}\\
&\hspace{3.2em}\begin{aligned}
\sigma_n
&= \sigma_\phi(x_{1:rn}, c_{1:\pi(n)}).
\end{aligned}
\label{eq:posterior_var}
\end{align}
During training, we sample each latent via the reparameterization trick for gradient-based optimization:
\begin{align}
z_n = \mu_n + \sigma_n \odot \epsilon_n,
\quad \epsilon_n \sim \mathcal{N}(\mathbf{0}, \mathbf{I}),
\label{eq:reparam}
\end{align}
where $\odot$ denotes element-wise multiplication.

\noindent\textbf{Text Conditioning.}
We encode each prompt $\mathcal{P}_i$ with a frozen DistilBERT~\cite{sanh2019distilbert} and use its token-level embeddings $c_i$.
While causal self-attention over the latent sequence maintains motion continuity, we make the model follow each prompt faithfully by conditioning the $n$-th position only on $c_{\pi(n)}$ via cross-attention in every transformer layer:
\begin{equation}
  h_n \leftarrow h_n + \mathrm{CrossAttn}\big(h_n,\, c_{\pi(n)}\big),
  \label{eq:text_cross_attn}
\end{equation}
where the hidden state $h_n$ of the $n$-th position serves as the query and $c_{\pi(n)}$ as the keys and values.

\subsection{Text-Conditioned Motion Modeling}
\label{sec:ar_modeling}
Given the latent sequence $\{z_n\}_{n=1}^{N}$ inferred by the encoder, a transformer-based causal decoder embeds each latent with a linear layer and processes the sequence through causal transformer layers.
It then feeds the transformer outputs into two heads: (i) a prior head that autoregressively predicts the next-latent distribution, and (ii) a motion head that reconstructs the motion frames.

\noindent\textbf{Switching-Informed Autoregressive Prior.} 
Unlike the class-conditional tasks that the original EVA~\cite{shiohara2026empirical} performs, where a single condition is applied to all the preceding tokens, streaming text-to-motion synthesis feeds multiple text prompts over time.
We found that prompt-wise token conditioning with cross-attention does not fully control generation, especially for subsequent text prompts.
We therefore introduce a learnable switch token $s$, which attends to the preceding motion context and explicitly informs subsequent motion generation of each prompt change.
When $\pi(n) \ge 2$, we insert $s$ into the input sequence of the decoder, and the prior head predicts the parameters of a diagonal Gaussian distribution over the next latent as follows:
\begin{align}
&p_\omega(z_n \given z_{1:n-1}, c_{1:\pi(n)})
= \mathcal{N}\big(z_n \,;\, \hat{\mu}_n, \hat{\sigma}_n^2\big),
\label{eq:transition_dist}\\
&\hspace{2em}\begin{aligned}
\hat{\mu}_n
&= \mu_\omega(z_{1:n-1}, s, c_{1:\pi(n)}),
\end{aligned}
\label{eq:transition_mean}\\
&\hspace{2em}\begin{aligned}
\hat{\sigma}_n
&= \sigma_\omega(z_{1:n-1}, s, c_{1:\pi(n)}),
\end{aligned}
\label{eq:transition_var}
\end{align}
where $p_\omega(z_1 \given z_{1:0}, c_{1:\pi(1)}) := p_\omega(z_1 \given c_1)$. 

\noindent\textbf{Causal Motion Reconstruction.}
The motion head consists of causal convolutions and a linear projection to upsample the transformer outputs by a factor of $r$. 
It reconstructs $r$ frames corresponding to each latent $z_n$, modeling $p_\theta(x_{r(n-1)+1:rn} \given z_{1:n}, c_{1:\pi(n)})$.

\subsection{Training Objective for Streaming Generation}
For streaming motion generation, we optimize the entire model by minimizing the following objective:
\begin{equation}
\mathcal{L} = \mathcal{L}_{\mathrm{Rec}}
+ \beta\,\frac{1}{N}\sum_{n=1}^{N} D_{\mathrm{KL}}\big(q_n \,\|\, p_n\big)
+ \lambda\,\mathcal{L}_{\mathrm{Align}},
\label{eq:main_loss_stream}
\end{equation}
\vspace{-\baselineskip}
\begin{align}
q_n &= q_\phi(z_n \given x_{1:rn}, c_{1:\pi(n)}),
\label{eq:kl_posterior}\\
p_n &= p_\omega(z_n \given z_{1:n-1}, c_{1:\pi(n)}),
\label{eq:kl_prior}
\end{align}
where $\mathcal{L}_{\mathrm{Rec}}$ denotes the L2 reconstruction loss between the input and reconstructed motions, averaged over frames.
Following CMDM~\cite{yu2026causal}, we apply an alignment loss $\mathcal{L}_{\mathrm{Align}}$ that aligns the latents $z_n$ with text-aligned, part-level features from a frozen Part-TMR~\cite{yu2025remogpt} motion encoder.
For streaming training, we separately extract these features from each motion segment corresponding to $\mathcal{P}_i$, and supervise the corresponding latents.

\begin{table*}[t]
\centering
\resizebox{\textwidth}{!}{%
\begin{tabular}{l c cccc cccc}
\toprule
\multirow{2}{*}{Method} & \multirow{2}{*}{First-Frame (ms)} & \multicolumn{4}{c}{Subsequence} & \multicolumn{4}{c}{Transition} \\
\cmidrule(lr){3-6} \cmidrule(lr){7-10}
 & & R-Top3$\uparrow$ & sFID$\downarrow$ & Div$\rightarrow$ & MM-Dist$\downarrow$ & tFID$\downarrow$ & Div$\rightarrow$ & PJ$\rightarrow$ & AUJ$\downarrow$ \\
\midrule
GT & -- & \val{0.738}{.004} & \val{0.000}{.000} & \val{9.360}{.143} & \val{2.720}{.000} & \val{0.000}{.000} & \val{8.365}{.090} & \val{0.029}{.000} & \val{0.000}{.000} \\
\midrule
\textit{Offline Evaluation}\\
DART & \underline{36.3} & \val{0.742}{.002} & \val{0.496}{.007} & \val{9.205}{.091} & \underline{\val{2.608}{.008}} & \val{1.678}{.019} & \val{7.975}{.085} & \val{0.440}{.003} & \val{1.639}{.008} \\
MotionStreamer & 133.3 & \val{0.717}{.004} & \val{0.162}{.006} & \val{9.210}{.167} & \val{3.129}{.013} & \val{0.465}{.029} & \textbf{\val{8.358}{.112}} & \textbf{\val{0.053}{.000}} & \textbf{\val{0.298}{.004}} \\
FloodDiffusion & 182.2 & \val{0.736}{.003} & \val{0.255}{.005} & \underline{\val{9.307}{.135}} & \val{2.635}{.005} & \val{1.286}{.031} & \val{8.291}{.049} & \val{0.127}{.000} & \val{1.209}{.002} \\
CMDM & 894.3 & \textbf{\val{0.812}{.003}} & \textbf{\val{0.059}{.001}} & \val{9.476}{.125} & \textbf{\val{2.417}{.008}} & \textbf{\val{0.283}{.007}} & \val{8.091}{.109} & \val{0.112}{.000} & \val{0.823}{.003} \\
\rowcolor{lightcyan}
\methodname (Ours) & \textbf{35.1} & \underline{\val{0.774}{.003}} & \underline{\val{0.078}{.002}} & \textbf{\val{9.387}{.169}} & \val{2.656}{.006} & \underline{\val{0.301}{.020}} & \underline{\val{8.429}{.064}} & \underline{\val{0.109}{.000}} & \underline{\val{0.752}{.002}} \\
\midrule
\textit{Online Evaluation}\\

DART & \underline{73.6} & \underline{\val{0.699}{.002}} & \underline{\val{0.505}{.009}} & \underline{\val{9.027}{.151}} & \underline{\val{3.169}{.004}} & \val{1.668}{.025} & \val{7.873}{.075} & \val{0.441}{.003} & \val{1.606}{.008} \\
MotionStreamer & 1614.5 & \val{0.256}{.002} & \val{28.841}{.079} & \val{5.068}{.170} & \val{7.632}{.010} & \val{4.527}{.037} & \val{7.386}{.094} & \val{0.450}{.002} & \val{1.363}{.005} \\
FloodDiffusion & 563.7 & \val{0.554}{.002} & \val{2.487}{.016} & \val{8.447}{.131} & \val{4.749}{.007} & \underline{\val{1.042}{.022}} & \textbf{\val{8.260}{.091}} & \underline{\val{0.120}{.001}} & \underline{\val{1.144}{.004}} \\
CMDM & 3691.6 & \val{0.153}{.002} & \val{51.539}{.060} & \val{2.154}{.114} & \val{8.474}{.002} & \val{2.538}{.090} & \val{6.994}{.038} & \val{0.751}{.007} & \val{2.127}{.018} \\
\rowcolor{lightcyan}
\methodname (Ours) & \textbf{39.8} & \textbf{\val{0.753}{.003}} & \textbf{\val{0.133}{.004}} & \textbf{\val{9.234}{.186}} & \textbf{\val{2.854}{.007}} & \textbf{\val{0.315}{.020}} & \underline{\val{8.234}{.105}} & \textbf{\val{0.110}{.000}} & \textbf{\val{0.761}{.003}} \\
\bottomrule
\end{tabular}}
\caption{\textbf{Quantitative Results of Streaming Generation on BABEL.} We report the average over 10 runs with 95\% confidence intervals. \textbf{Bold} and \underline{underline} indicate the best and second-best results, respectively. Our method achieves the lowest First-Frame latency while maintaining competitive motion quality and smooth transitions.
}
\label{tab:babel}
\end{table*}

\subsection{Streaming Inference}
\label{sec:inference}

At inference, we sample the initial latent $\hat{z}_1 \sim p_{\omega}(z_1 \given c_1)$ by feeding a BOS token into the decoder, and then autoregressively sample subsequent latents using a KV cache. 
When a new prompt arrives, we append the switch token $s$ to the input sequence of the decoder to generate motion conditioned on the new prompt.

\noindent\textbf{Multi-Prompt Inference.}
We observed that naively appending a switch token at every prompt change degrades motion quality as the number of prompts increases: such long histories containing multiple prompt switches are not encountered during training.
To avoid this, we compute an additional KV cache that holds only the motion context of the current prompt.
Specifically, while generating motion for prompt $\mathcal{P}_i$, we also process the same sampled latents using the additional KV cache initialized with a BOS token conditioned on $c_i$. 
When the next prompt $\mathcal{P}_{i+1}$ arrives, we use this cache as the decoder context and append the switch token $s$ to it.
This allows the decoder context to contain only a single prompt switch, as in training, without restarting motion generation or recomputing the preceding latents.
Please refer to Appendix~\ref{sec:multi_prompt_streaming} for more details.

\noindent\textbf{Prompt-Wise Linear Guidance.}
To faithfully follow a new input prompt while preserving continuity with the preceding motion, we apply classifier-free guidance (CFG)~\cite{ho2021classifierfree} with a prompt-wise linear schedule to the predicted mean of the latent distribution as follows:
\begin{align}
\mu_\omega(\cdot, c_{1:\pi(n)})
&\leftarrow
\mu_\omega(\cdot, \varnothing) \nonumber\\
&\quad + w_n\big(\mu_\omega(\cdot, c_{1:\pi(n)}) - \mu_\omega(\cdot, \varnothing)\big),
\label{eq:cfg}\\
w_n &= 1 + (w_{\mathrm{tgt}}-1)\min\big(1, k_n/R\big),
\label{eq:cfg_scale}\\
k_n &= \big|\{m \le n \mid \pi(m) = \pi(n)\}\big|,
\label{eq:cfg_index}
\end{align}
where $\cdot$ denotes the preceding sampled latents $\hat{z}_{1:n-1}$ and the switch token $s$ for $\pi(n) \geq 2$. Here, $w_{\mathrm{tgt}}$ is the target guidance scale, and $R$ is the average number of latents per prompt in the training set.
\section{Experiments}
\subsection{Experimental Setup}
\noindent\textbf{Datasets.}
We evaluate streaming generation on BABEL~\cite{BABEL:CVPR:2021} and SnapMoGen~\cite{guo2025snapmogen}.
BABEL provides frame-level action labels that change over time within a single motion sequence, and SnapMoGen segments long motion sequences into temporally continuous clips (4--12 seconds), each paired with multiple detailed descriptions.
For BABEL, we follow prior work~\cite{cai2026flooddiffusion} and use the 263-dimensional motion representation at 20 fps, and for SnapMoGen, we use its original 296-dimensional representation at 30 fps. We follow the official data splits for both datasets.

\begin{table*}[t]
\centering
\resizebox{\textwidth}{!}{%
\begin{tabular}{l c cccc cccc}
\toprule
\multirow{2}{*}{Method} & \multirow{2}{*}{First-Frame (ms)} & \multicolumn{4}{c}{Subsequence} & \multicolumn{4}{c}{Transition} \\
\cmidrule(lr){3-6} \cmidrule(lr){7-10}
 & & R-Top3$\uparrow$ & sFID$\downarrow$ & Div$\rightarrow$ & MM-Dist$\downarrow$ & tFID$\downarrow$ & Div$\rightarrow$ & PJ$\rightarrow$ & AUJ$\downarrow$ \\
\midrule
GT & -- & \val{0.987}{.001} & \val{0.000}{.000} & \val{19.753}{.067} & \val{15.412}{.012} & \val{0.000}{.000} & \val{18.657}{.063} & \val{0.991}{.000} & \val{0.000}{.000} \\
\midrule
\textit{Offline Evaluation}\\
DART & \underline{38.8} & \val{0.604}{.004} & \val{52.525}{.213} & \val{19.416}{.083} & \val{29.474}{.040} & \val{63.955}{.248} & \underline{\val{19.248}{.064}} & \val{28.931}{.228} & \val{232.589}{1.442} \\
MotionStreamer & 125.7 & \val{0.265}{.003} & \val{64.895}{.237} & \val{18.899}{.069} & \val{35.117}{.049} & \val{86.125}{.498} & \val{16.929}{.130} & \textbf{\val{0.698}{.008}} & \textbf{\val{4.709}{.129}} \\
FloodDiffusion & 157.8 & \val{0.034}{.002} & \val{134.119}{.358} & \val{17.052}{.100} & \val{38.632}{.024} & \val{139.665}{.326} & \val{15.013}{.103} & \val{3.892}{.019} & \val{75.854}{.483} \\
CMDM & 921.0 & \textbf{\val{0.933}{.002}} & \textbf{\val{15.978}{.051}} & \underline{\val{19.965}{.063}} & \textbf{\val{21.654}{.019}} & \underline{\val{27.910}{.302}} & \val{19.308}{.072} & \val{3.058}{.016} & \val{22.454}{.192} \\
\rowcolor{lightcyan}
\methodname (Ours) & \textbf{31.1} & \underline{\val{0.736}{.003}} & \underline{\val{24.453}{.079}} & \textbf{\val{19.667}{.065}} & \underline{\val{26.323}{.033}} & \textbf{\val{23.031}{.211}} & \textbf{\val{18.846}{.080}} & \underline{\val{1.592}{.043}} & \underline{\val{10.772}{.339}} \\
\midrule
\textit{Online Evaluation}\\
DART & \underline{75.0} & \val{0.605}{.004} & \val{51.676}{.247} & \val{19.381}{.069} & \val{29.339}{.048} & \val{64.504}{.285} & \val{19.217}{.045} & \val{31.861}{.257} & \val{218.928}{1.756} \\
MotionStreamer & 1259.2 & \val{0.182}{.002} & \val{74.748}{.250} & \val{19.329}{.056} & \val{35.986}{.030} & \underline{\val{25.865}{.249}} & \underline{\val{18.204}{.078}} & \underline{\val{2.864}{.025}} & \underline{\val{23.361}{.099}} \\
FloodDiffusion & 630.4 & \val{0.033}{.001} & \val{130.394}{.618} & \val{17.326}{.082} & \val{38.858}{.037} & \val{136.207}{.739} & \val{14.842}{.060} & \val{3.703}{.025} & \val{45.663}{.385} \\
CMDM & 2607.1 & \underline{\val{0.726}{.003}} & \underline{\val{27.362}{.095}} & \underline{\val{19.649}{.084}} & \textbf{\val{26.316}{.029}} & \val{31.328}{.189} & \val{19.337}{.048} & \val{5.107}{.024} & \val{32.951}{.177} \\
\rowcolor{lightcyan}
\methodname (Ours) & \textbf{45.6} & \textbf{\val{0.734}{.002}} & \textbf{\val{24.537}{.152}} & \textbf{\val{19.669}{.079}} & \underline{\val{26.355}{.040}} & \textbf{\val{22.834}{.239}} & \textbf{\val{18.909}{.093}} & \textbf{\val{1.587}{.028}} & \textbf{\val{10.638}{.283}} \\
\bottomrule
\end{tabular}}
\caption{\textbf{Quantitative Results of Long-Horizon Streaming Generation on SnapMoGen.}}
\label{tab:snapmogen}
\end{table*}

\begin{table}[t]
    \centering
    \setlength{\tabcolsep}{5pt}
    \renewcommand{\arraystretch}{1.0}
    \resizebox{\columnwidth}{!}{
    \begin{tabular}{lccc}
        \toprule
        Method & First-Frame (ms) & sFID$\downarrow$ & tFID$\downarrow$ \\
        \midrule
        \multicolumn{4}{l}{\textit{BABEL (offline)}} \\
        \midrule
        DART (10 steps)            & 36.3 & \val{0.496}{.007} & \val{1.678}{.019} \\
        MotionStreamer (10 steps)  & 32.1 & \val{0.409}{.015} & \underline{\val{0.477}{.024}} \\
        FloodDiffusion (5 steps)   & 83.9 & \val{0.293}{.005} & \val{1.308}{.028} \\
        CMDM (2 steps)             & 36.9 & \underline{\val{0.164}{.003}} & \val{2.381}{.019} \\
        \rowcolor{lightcyan}
        \methodname (Ours)         & 35.1 & \textbf{\val{0.078}{.002}} & \textbf{\val{0.301}{.020}} \\
        \midrule
        \multicolumn{4}{l}{\textit{BABEL (online)}} \\
        \midrule
        DART (10 steps)            & 73.6  & \underline{\val{0.505}{.009}} & \val{1.668}{.025} \\
        MotionStreamer (10 steps)  & 283.8 & \val{3.581}{.030} & \val{1.877}{.038} \\
        FloodDiffusion (5 steps)   & 368.0 & \val{1.253}{.014} & \underline{\val{1.066}{.020}} \\
        CMDM (2 steps)             & 139.7 & \val{1.628}{.009} & \val{1.743}{.017} \\
        \rowcolor{lightcyan}
        \methodname (Ours)         & 39.8  & \textbf{\val{0.133}{.004}} & \textbf{\val{0.315}{.020}} \\
        \midrule
        \multicolumn{4}{l}{\textit{SnapMoGen (offline)}} \\
        \midrule
        DART (10 steps)            & 38.8 & \val{52.525}{.213} & \val{63.955}{.248} \\
        MotionStreamer (10 steps)  & 32.3 & \val{62.183}{.425} & \val{84.834}{.651} \\
        FloodDiffusion (5 steps)   & 82.4 & \val{166.207}{.439} & \val{167.423}{.471} \\
        CMDM (2 steps)             & 38.1 & \underline{\val{31.973}{.146}} & \underline{\val{51.919}{.262}} \\
        \rowcolor{lightcyan}
        \methodname (Ours)         & 31.1 & \textbf{\val{24.453}{.079}} & \textbf{\val{23.031}{.211}} \\
        \midrule
        \multicolumn{4}{l}{\textit{SnapMoGen (online)}} \\
        \midrule
        DART (10 steps)            & 75.0  & \val{51.676}{.247} & \val{64.504}{.285} \\
        MotionStreamer (10 steps)  & 283.4 & \val{56.070}{.310} & \val{54.313}{.532} \\
        FloodDiffusion (5 steps)   & 420.8 & \val{165.952}{.605} & \val{166.606}{.595} \\
        CMDM (2 steps)             & 138.5 & \underline{\val{31.422}{.140}} & \underline{\val{54.302}{.270}} \\
        \rowcolor{lightcyan}
        \methodname (Ours)         & 45.6  & \textbf{\val{24.537}{.152}} & \textbf{\val{22.834}{.239}} \\
        \bottomrule
    \end{tabular}}
    \caption{\textbf{Comparison at Matched First-Frame (ms).} We compare motion quality with the baselines at matched latencies.}
    \label{tab:same_ttff}
\end{table}

\noindent\textbf{Implementation Details.}
We use 13 transformer layers with a hidden size of 512, and 8 attention heads for both encoder and decoder, with a temporal compression ratio of $r=4$ and a latent dimension of 64.
On both datasets, we train for 2K epochs using AdamW~\cite{loshchilov2018decoupled} with a batch size of 256, and a constant learning rate of $1\times10^{-4}$ after a 50-epoch linear warmup. We set the loss weights to $\beta=1$ and $\lambda=0.1$. For CFG, we drop the text condition with a probability of 0.1.
We update the exponential moving average (EMA) of the model weights using a decay rate of 0.9999 and use the EMA weights for evaluation. 
All models are trained on NVIDIA A100 GPUs.
At inference, we set the target guidance scale $w_{\mathrm{tgt}}=8$ for both datasets, and $R=9$ and $55$ in \cref{eq:cfg_scale} for BABEL and SnapMoGen, respectively, which correspond to the average number of latents per prompt in each training set.

\noindent\textbf{Evaluation Metrics.}
Following the standard evaluation protocol of prior work~\cite{guo2022generating,tevet2023human,zhang2023generating}, we evaluate (1) motion quality with Fr\'echet Inception Distance (FID)~\cite{heusel2017gans}, computed separately on subsequences (sFID) and transitions (tFID); (2) diversity (Div), the average distance between random motion pairs; and (3) text-motion alignment with R-Precision (R-Top3), the top-3 retrieval accuracy, and Multi-Modal Distance (MM-Dist), the average motion-text feature distance.
We further evaluate (4) transition smoothness with Peak Jerk (PJ), the maximum jerk over all joints, and Area Under the Jerk curve (AUJ)~\cite{barquero2024seamless}, the total deviation of jerk from the dataset average; and (5) responsiveness with First-Frame latency~\cite{xiao2025motionstreamer}, the time from receiving a new prompt to outputting its first motion frame.

\noindent\textbf{Online Evaluation.}
In addition to the conventional offline evaluation protocol where latency does not affect motion quality metrics, we introduce an online evaluation protocol to assess model performance under real-time constraints.
Concretely, all methods start from a standing pose, and each text prompt is provided at the timestamp annotated in the dataset.
When a new prompt is input, the ongoing generation is aborted and generation for the new prompt begins. 
Generated frames are stored in a buffer and rendered in order; if the buffer is empty, the last rendered frame is repeated.
We then evaluate the rendered frames using the same metrics as in the offline evaluation, capturing the impact of inference latency on generation quality.
All methods run on 8 cores of an AMD EPYC 7B13 CPU.
More details are provided in Appendix~\ref{sec:online_eval_setting}.

\noindent\textbf{Baseline Setup.}
We compare \methodname with text-driven streaming motion generation methods: DART~\cite{zhao2025dartcontrol}, MotionStreamer~\cite{xiao2025motionstreamer}, FloodDiffusion~\cite{cai2026flooddiffusion}, and CMDM~\cite{yu2026causal}.
For fair comparisons, we train all baselines from scratch with the same data splits and motion representation.
Each baseline provides official training code for only one dataset, so we adopt its settings for the other.
Since DART employs a CLIP text encoder~\cite{radford2021learning} that truncates the long descriptions in SnapMoGen, we replace it with Sentence-T5~\cite{ni2022sentence}, as used in MotionStreamer.
We do not compare with ARDY~\cite{zhao2026autoregressive}, as its publicly available checkpoints are trained on a proprietary dataset with a different motion representation and its training code has not been released.

\subsection{Quantitative Results}
\noindent\textbf{Offline Streaming Generation.}
Tables~\ref{tab:babel} and~\ref{tab:snapmogen} report the results on BABEL and SnapMoGen, respectively. 
On both datasets, \methodname achieves the lowest first-frame latency, responding over 25$\times$ faster than CMDM, while achieving competitive motion quality.
CMDM performs better on several metrics, but at a substantial latency cost, since it iteratively denoises a chunk of latents.
DART runs at a latency comparable to ours, but produces jerky motion, as reflected in its highest PJ and AUJ, since it generates motion conditioned only on a short history context.
FloodDiffusion and MotionStreamer compress motion frames into low-dimensional latents (4 and 16 dimensions, respectively), and thus their performance drops sharply on SnapMoGen, with long-horizon motions and complex prompts.

\begin{figure*}[t]
\centering
\begin{subfigure}{\textwidth}
    \centering
    \includegraphics[width=\linewidth]{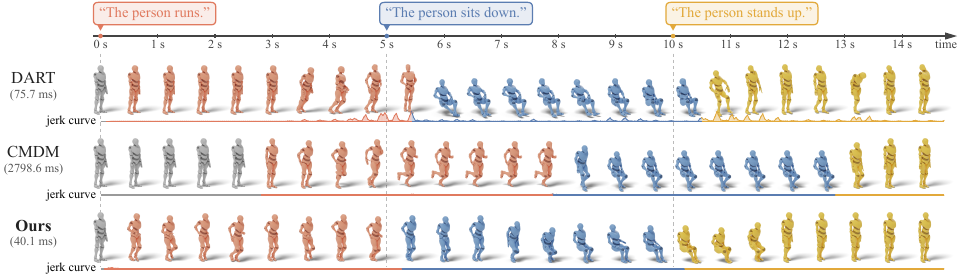}
    \caption{Long-interval prompt switches. First-frame latencies: DART 75.7\,ms, CMDM 2798.6\,ms, Ours 40.1\,ms.}
    \label{fig:qualitative_a}
\end{subfigure}
\\[1ex]
\begin{subfigure}{\textwidth}
    \centering
    \includegraphics[width=\linewidth]{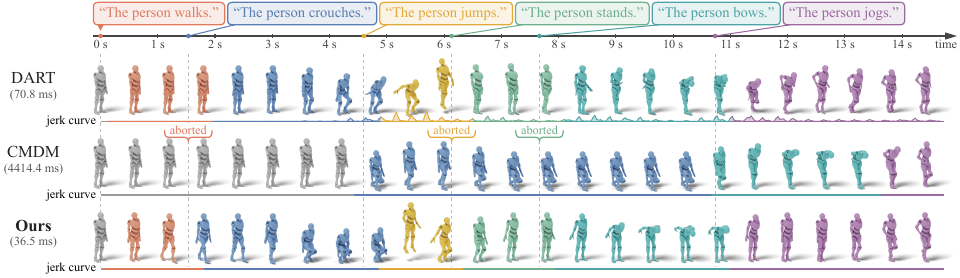}
    \caption{Short-interval prompt switches. First-frame latencies: DART 70.8\,ms, CMDM 4414.4\,ms, Ours 36.5\,ms.}
    \label{fig:qualitative_b}
\end{subfigure}
\caption{\textbf{Qualitative results of online motion generation.} DART produces discontinuous motion, which appears as jerk spikes concentrated around prompt switches.
CMDM, due to its chunk-wise generation, cannot keep up when prompts switch frequently (Fig.~\ref{fig:qualitative_b}): generation for a prompt is aborted when the next one arrives. In contrast, our method generates motions faithful to each prompt with smooth transitions, even when prompts switch frequently. }
\label{fig:qualitative}
\end{figure*}

\noindent\textbf{Online Streaming Generation.}
MotionStreamer autoregressively generates each motion token with dozens of denoising steps, leading to latency that accumulates over time.
CMDM generates motion chunk by chunk and thus struggles to respond to frequent prompt switches, particularly on BABEL.
These limitations cause substantial performance degradation in the online setting compared to offline generation.
In contrast, \methodname eliminates iterative denoising, enabling low-latency generation and achieving the best results on most metrics under real-time constraints.

\noindent\textbf{Comparison at Matched Latency.}
In Table~\ref{tab:same_ttff}, we compare with the baselines at matched latencies. 
For each baseline, we determine the number of denoising steps that matches our First-Frame latency in the offline setting, and then evaluate it with this configuration in both the offline and online settings.
FloodDiffusion adopts a diffusion-forcing scheme with a window of 5 latents, so we use 5 steps, the minimum its noise schedule allows. 
Fewer denoising steps generally degrade the motion quality of the baselines, indicating that these autoregressive diffusion methods rely on iterative denoising and trade quality for latency.
In contrast, \methodname achieves both low latency and high fidelity with a single decoder step.

\subsection{Qualitative Results}
\label{sec:qualitative}
We show a qualitative comparison of online motion generation in Fig.~\ref{fig:qualitative}.
DART exhibits noticeable jitter, as indicated by the jerk curves, since it conditions on only a short history context.
CMDM produces continuous motion when the denoising of each chunk completes before the next prompt arrives, albeit with an initial delay (Fig.~\ref{fig:qualitative_a}).
Under short-interval prompt switches, however, CMDM restarts denoising for each new prompt before the ongoing denoising completes, so the generation for some prompts is aborted without producing any motion (Fig.~\ref{fig:qualitative_b}).
In contrast, \methodname achieves both low latency and natural transitions between prompts, owing to the switching-informed autoregressive prior and the prompt-wise linear guidance.
%

\subsection{Framework Analysis}
\label{sec:framework_analysis}

\begin{figure}[t]
\centering
\includegraphics[width=\columnwidth]{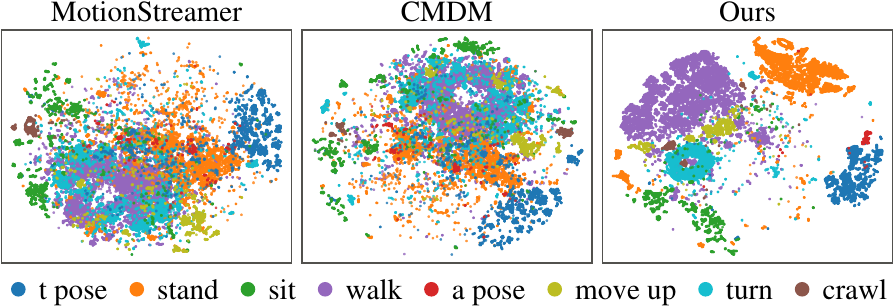}
\caption{\textbf{Latent space visualization.} We visualize the latent spaces with t-SNE on BABEL, colored by action label.}
\label{fig:vis_latent}
\end{figure}

\noindent\textbf{Latent Space Visualization.}
Fig.~\ref{fig:vis_latent} visualizes the latent spaces with t-SNE on BABEL for the most frequent action labels.
The latent space of \methodname forms compact clusters corresponding to action labels, whereas those of MotionStreamer and CMDM are more entangled across actions.
Diffusion models can represent such a complex distribution through multiple denoising steps, at the cost of inference speed. 
We hypothesize that the semantically structured latent space enables \methodname to generate plausible motions in a single decoder step.

\begin{table}[t]
\centering
\setlength{\tabcolsep}{4pt}
\resizebox{\linewidth}{!}{%
\begin{tabular}{lcccc}
\toprule
Method & R-Top3$\uparrow$ & sFID$\downarrow$ & MM-Dist$\downarrow$ & tFID$\downarrow$ \\
\midrule
GT                                   & 0.738 & 0.000 & 2.720 & 0.000 \\
\midrule
$\mathcal{N}(\mathbf{0}, \mathbf{I})$ Prior~\cite{kingma2013auto}             & 0.722 & 0.641 & 2.952 & 1.575 \\
\rowcolor{lightcyan}
Empirical AR Prior~\cite{shiohara2026empirical}  & \textbf{0.774} & \textbf{0.078} & \textbf{2.656} & \textbf{0.301} \\
\midrule
Full Attention Encoder                         & 0.766 & 0.168 & 2.733 & 0.338 \\
\rowcolor{lightcyan}
Causal Attention Encoder                                 & \textbf{0.774} & \textbf{0.078} & \textbf{2.656} & \textbf{0.301} \\
\midrule
Vanilla  & 0.767 & 0.116 & 2.794 & 0.322 \\
Repeated BOS Token & 0.762 & 0.195 & 2.795 & 0.857 \\
\rowcolor{lightcyan}
Switch Token     & \textbf{0.774} & \textbf{0.078} & \textbf{2.656} & \textbf{0.301} \\
\midrule
Compression $r=1$                                & 0.740 & 0.216 & 3.062 & 0.535 \\
Compression $r=2$                                & 0.761 & 0.156 & 2.828 & 0.445 \\
\rowcolor{lightcyan}
Compression $r=4$                         & \textbf{0.774} & \textbf{0.078} & \textbf{2.656} & \textbf{0.301} \\
Compression $r=8$                                & 0.722 & 1.611 & 3.549 & 2.968 \\
\bottomrule
\end{tabular}}
\caption{\textbf{Ablation Study on Model Components.}}
\label{tab:ablation_component}
\end{table}

\noindent\textbf{Model Components.}
We analyze the components of our model on the BABEL dataset in Table~\ref{tab:ablation_component}.
A fixed standard-Gaussian $\mathcal{N}(\mathbf{0}, \mathbf{I})$ prior~\cite{kingma2013auto} leads to a latent distribution mismatch between training and inference, substantially degrading generation quality; this motivates us to adopt the empirical AR prior~\cite{shiohara2026empirical}.
Replacing full attention with causal attention improves all the metrics; this suggests that restricting the posterior to preceding observations improves its compatibility with the autoregressive prior, particularly in streaming settings with variable-length generation and sequential prompt changes.
Our switch token outperforms both alternatives: placing no token at prompt switches (denoted as ``Vanilla'') and reusing the BOS token there (denoted as ``Repeated BOS Token").
This indicates that the switch token makes the model aware of switching to semantically different motions, which is important for interactive generation.
To investigate the effect of temporal compression, we compare $r \in \{1, 2, 4, 8\}$. Among them, $r=4$ achieves the best results.
We hypothesize that a smaller $r$ requires more autoregressive steps for a motion of the same length, making errors more likely to accumulate, whereas a larger $r$ forces a single latent to represent many frames, making it difficult to capture fine-grained motion details.
%

\begin{figure}[t]
\centering
\includegraphics[width=\columnwidth]{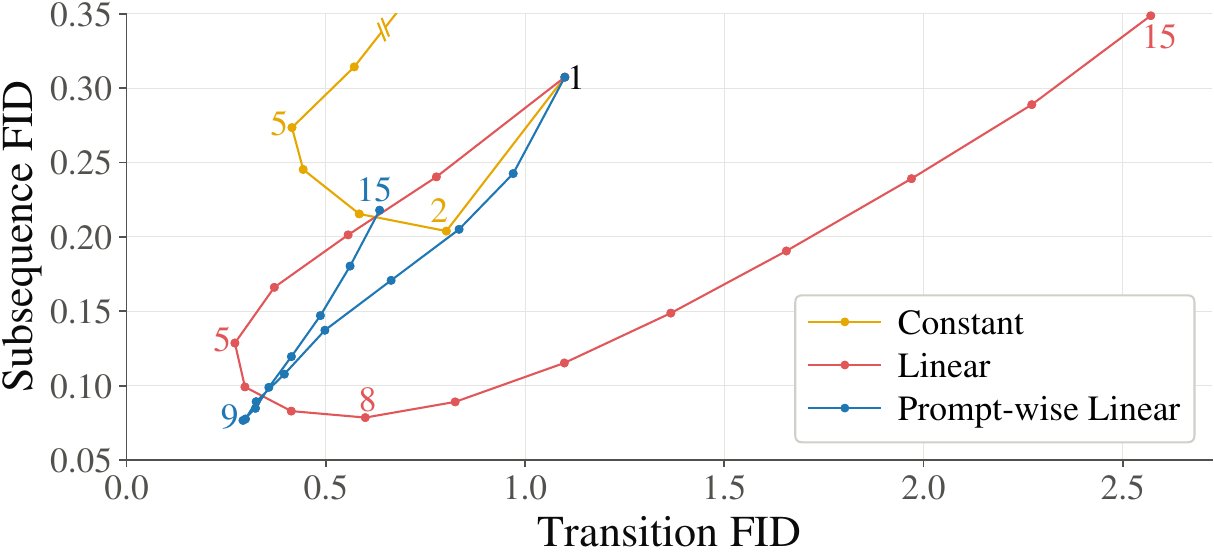}
\caption{\textbf{Effect of Classifier-Free Guidance.} 
We report FID across different target guidance scales $w_{\mathrm{tgt}} \in [1, 15]$, comparing our prompt-wise linear schedule with a constant schedule and a linear schedule that increases the scale over the first $R$ latents of the whole sequence without being reset at prompt switches.
}
\label{fig:cfg_curve}
\end{figure}

\noindent\textbf{Guidance Schedule.}
In Fig.~\ref{fig:cfg_curve}, we compare our prompt-wise linear schedule with constant and linear schedules.
The constant schedule imposes strong guidance from the first latent of each new prompt, which disrupts continuity with the preceding motion. 
The linear schedule yields a smooth start of the sequence, but strong guidance can be imposed at prompt switches; in contrast, our prompt-wise linear schedule gradually increases the scale from the beginning of each prompt, improving the balance between smooth transitions and faithfulness.
\section{Limitations}
Although our method achieves substantial improvements in real-time motion synthesis, several limitations remain:
1) Since \methodname targets real-time streaming motion synthesis, diffusion models that process the entire sequence bidirectionally at once~\cite{shafir2024human,barquero2024seamless} can outperform our method in offline scenarios.
2) As discussed in Sec.~\ref{sec:inference}, our model currently requires a heuristic solution to handle many prompt switches;
therefore, generalizing \methodname for multi-prompt scenarios without such heuristics can be a natural next step.

\section{Conclusion}
We presented \methodname, a streaming-native text-to-motion synthesis approach.
Building on the EVA framework that learns an autoregressive prior from data, we extended it to interactive streaming motion generation.
Our switching-informed prior and prompt-wise linear guidance enable faithful responses to new prompts while preserving smooth transitions.
On the offline streaming benchmarks BABEL and SnapMoGen, \methodname achieves competitive results against state-of-the-art methods with significantly faster generation.
Moreover, our online evaluation demonstrates that \methodname achieves superior performance under real-time constraints, establishing a new state-of-the-art baseline.
We hope \methodname opens up new possibilities for interactive motion generation.

\clearpage

{
    \small
    \bibliographystyle{ieeenat_fullname}
    \bibliography{main}
}

\clearpage
\maketitlesupplementary
\appendix

\section{Online Evaluation Setting}
\label{sec:online_eval_setting}
In the online evaluation, we assume an interactive setting in which prompts $\{\mathcal{P}_i\}_{i=1}^{I}$ are given sequentially while the motion is generated and rendered in real time.
The model stores generated frames in a buffer, from which they are rendered at the dataset frame rate, \ie, 20\,fps for BABEL~\cite{BABEL:CVPR:2021} and 30\,fps for SnapMoGen~\cite{guo2025snapmogen}, corresponding to frame intervals of 50\,ms and 33.3\,ms, respectively.
If the next frame has not been generated in time, the last rendered frame is repeated until the next frame is generated.
Each prompt is given at the time specified by its dataset annotation.
All metrics are computed on the rendered motion sequence, including the repeated frames.
We conduct the online experiments on 8 cores of an AMD EPYC 7B13 CPU.

\noindent\textbf{Continuous Rendering at Prompt Switches.}
Let $\tau$ denote the latency at a prompt switch, \ie, the time from the arrival of a new prompt until the first unit (a chunk of latents for CMDM~\cite{yu2026causal} and a single latent for the other methods) conditioned on the new prompt is generated.
We measure $\tau$ on 8 cores of an AMD EPYC 7B13 CPU and report it in Table~\ref{tab:online_unit_time}.
When a new prompt $\mathcal{P}_{i}$ is given at time $u$, the frames of the first unit conditioned on it cannot be rendered before $u+\tau$, since the switch takes time $\tau$.
To keep rendering during $[u, u+\tau)$, the buffer should hold previously generated frames that cover this interval.
We describe below how a prompt switch is handled for each model. 

\begin{itemize}[wide=0pt]
\item \textbf{\methodname .}
The latency at a prompt switch is about 41\,ms on BABEL and 52\,ms on SnapMoGen.
This fits within the frame interval of BABEL (50\,ms at 20\,fps) but not within that of SnapMoGen (about 33\,ms at 30\,fps).
Therefore, when a new prompt $\mathcal{P}_{i}$ is given, the switch token $s$ is inserted right after the buffered latent that follows the one being rendered, and generation proceeds conditioned on $\mathcal{P}_{i}$.
This ensures that at least one latent (4 frames) remains to be rendered while the first latent for $\mathcal{P}_{i}$ is generated, keeping the rendering continuous.
We apply the same procedure to both datasets.

\begin{table}[t]
\centering
\setlength{\tabcolsep}{4pt}
\resizebox{\ifdim\width>\columnwidth\columnwidth\else\width\fi}{!}{%
\begin{tabular}{lccccc}
\toprule
& & \multicolumn{2}{c}{Generation per Unit (ms)} & \multicolumn{2}{c}{Latency at Switch $\tau$ (ms)} \\
\cmidrule(lr){3-4} \cmidrule(lr){5-6}
Method & Frames & BABEL & SnapMoGen & BABEL & SnapMoGen \\
\midrule
DART~\cite{zhao2025dartcontrol}              & 8  & \underline{76.7} & \underline{77.7} & \underline{76.1} & \underline{75.5} \\
MotionStreamer~\cite{xiao2025motionstreamer} & 4  & 1256.9 & 1240.8 & 1283.9 & 1269.6 \\
FloodDiffusion~\cite{cai2026flooddiffusion}  & 4  & 113.7  & 189.2  & 587.4  & 1182.9 \\
CMDM~\cite{yu2026causal}                     & 80 & 2981.1 & 3094.6 & 2690.2 & 2605.1 \\
\rowcolor{lightcyan}
\methodname~(Ours)                           & 4  & \textbf{22.5} & \textbf{22.2} & \textbf{41.4} & \textbf{51.5} \\
\bottomrule
\end{tabular}%
}
\caption{\textbf{Generation Time and Latency at a Prompt Switch.} In the online setting, we report the time to generate one unit and the latency $\tau$, defined as the time from when a new prompt is given until its first unit is generated. A unit is a chunk of 20 latents (80 frames) for CMDM~\cite{yu2026causal} and a single latent for the other methods, corresponding to 8 frames for DART~\cite{zhao2025dartcontrol} and 4 frames otherwise.}
\label{tab:online_unit_time}
\end{table}

\item \textbf{DART~\cite{zhao2025dartcontrol}.}
The latency at a prompt switch is about 76\,ms, exceeding the frame interval on both datasets.
DART thus generates the next primitive conditioned on $\mathcal{P}_{i}$ and the last 2 frames of the buffered motion primitive (8 frames) that follows the one being rendered.

\item \textbf{MotionStreamer~\cite{xiao2025motionstreamer}.}
Since generating one latent takes more than 1.2\,s (Table~\ref{tab:online_unit_time}), far longer than rendering it, no frames remain in the buffer.
Therefore, when $\mathcal{P}_{i}$ is given, generation continues from the last generated latent.

\begin{table*}[t]
\centering
\resizebox{\textwidth}{!}{%
\begin{tabular}{l c cccc cccc}
\toprule
\multirow{2}{*}{Method} & \multirow{2}{*}{First-Frame (ms)} & \multicolumn{4}{c}{Subsequence} & \multicolumn{4}{c}{Transition} \\
\cmidrule(lr){3-6} \cmidrule(lr){7-10}
 & & R-Top3$\uparrow$ & sFID$\downarrow$ & Div$\rightarrow$ & MM-Dist$\downarrow$ & tFID$\downarrow$ & Div$\rightarrow$ & PJ$\rightarrow$ & AUJ$\downarrow$ \\
\midrule
GT & -- & \val{0.719}{.002} & \val{0.000}{.000} & \val{9.211}{.102} & \val{2.838}{.000} & \val{0.000}{.000} & \val{8.292}{.073} & \val{0.029}{.000} & \val{0.000}{.000} \\
\midrule
\textit{Offline Evaluation}\\
DART & \underline{36.3} & \underline{\val{0.745}{.004}} & \val{0.305}{.009} & \textbf{\val{9.063}{.125}} & \textbf{\val{2.666}{.010}} & \val{1.156}{.031} & \val{7.912}{.069} & \val{0.443}{.003} & \val{1.705}{.012} \\
MotionStreamer & 133.3 & \val{0.437}{.004} & \val{4.827}{.137} & \val{7.909}{.095} & \val{5.195}{.027} & \val{4.611}{.166} & \val{7.497}{.122} & \textbf{\val{0.035}{.000}} & \textbf{\val{0.037}{.003}} \\
FloodDiffusion & 182.2 & \val{0.683}{.002} & \underline{\val{0.302}{.009}} & \underline{\val{9.020}{.104}} & \val{3.025}{.012} & \val{1.023}{.029} & \underline{\val{8.232}{.069}} & \val{0.127}{.001} & \val{1.215}{.005} \\
CMDM & 894.3 & \textbf{\val{0.753}{.003}} & \textbf{\val{0.127}{.004}} & \val{9.016}{.131} & \underline{\val{2.770}{.012}} & \textbf{\val{0.266}{.008}} & \val{7.947}{.082} & \val{0.106}{.000} & \val{0.724}{.003} \\
\rowcolor{lightcyan}
\methodname (w/o parallel KV cache) & \textbf{35.1} & \val{0.706}{.004} & \val{0.517}{.027} & \val{8.837}{.106} & \val{3.077}{.019} & \val{0.572}{.033} & \val{8.190}{.109} & \underline{\val{0.103}{.000}} & \underline{\val{0.653}{.004}} \\
\rowcolor{lightcyan}
\methodname (Ours) & \textbf{35.1} & \val{0.717}{.003} & \val{0.322}{.015} & \val{8.907}{.113} & \val{2.987}{.011} & \underline{\val{0.432}{.018}} & \textbf{\val{8.274}{.114}} & \val{0.108}{.000} & \val{0.707}{.002} \\
\midrule
\textit{Online Evaluation}\\
DART & \underline{70.8} & \val{0.598}{.003} & \underline{\val{0.468}{.010}} & \val{8.671}{.108} & \val{4.052}{.010} & \val{1.253}{.023} & \val{7.886}{.105} & \val{0.449}{.003} & \val{1.691}{.011} \\
MotionStreamer & 1747.6 & \val{0.224}{.003} & \val{19.152}{.213} & \val{6.858}{.077} & \val{7.734}{.017} & \val{7.572}{.148} & \val{7.087}{.110} & \val{0.196}{.001} & \val{0.792}{.005} \\
FloodDiffusion & 982.0 & \val{0.300}{.003} & \val{2.770}{.039} & \val{8.294}{.071} & \val{6.816}{.014} & \val{1.300}{.032} & \val{7.991}{.098} & \val{0.161}{.001} & \val{1.458}{.006} \\
CMDM & 7052.8 & \val{0.222}{.003} & \val{17.667}{.079} & \val{6.666}{.202} & \val{8.056}{.010} & \val{0.803}{.046} & \val{7.803}{.068} & \val{0.232}{.003} & \val{0.934}{.008} \\
\rowcolor{lightcyan}
\methodname (w/o parallel KV cache) & \textbf{37.1} & \underline{\val{0.641}{.001}} & \val{0.666}{.019} & \underline{\val{8.698}{.091}} & \underline{\val{3.580}{.012}} & \underline{\val{0.573}{.018}} & \underline{\val{8.236}{.122}} & \textbf{\val{0.104}{.000}} & \textbf{\val{0.659}{.003}} \\
\rowcolor{lightcyan}
\methodname (Ours) & \textbf{37.1} & \textbf{\val{0.660}{.005}} & \textbf{\val{0.417}{.022}} & \textbf{\val{8.808}{.122}} & \textbf{\val{3.466}{.018}} & \textbf{\val{0.432}{.022}} & \textbf{\val{8.286}{.150}} & \underline{\val{0.108}{.000}} & \underline{\val{0.715}{.003}} \\
\bottomrule
\end{tabular}}
\caption{\textbf{Quantitative Results of Multi-Prompt Streaming Generation on BABEL.} We evaluate sequences with at least 5 actions.}
\label{tab:babel_ge5}
\end{table*}
\begin{table*}[t]
\centering
\resizebox{\textwidth}{!}{%
\begin{tabular}{l c cccc cccc}
\toprule
\multirow{2}{*}{Method} & \multirow{2}{*}{First-Frame (ms)} & \multicolumn{4}{c}{Subsequence} & \multicolumn{4}{c}{Transition} \\
\cmidrule(lr){3-6} \cmidrule(lr){7-10}
 & & R-Top3$\uparrow$ & sFID$\downarrow$ & Div$\rightarrow$ & MM-Dist$\downarrow$ & tFID$\downarrow$ & Div$\rightarrow$ & PJ$\rightarrow$ & AUJ$\downarrow$ \\
\midrule
GT & -- & \val{0.988}{.001} & \val{0.000}{.000} & \val{19.881}{.052} & \val{15.040}{.028} & \val{0.000}{.000} & \val{18.659}{.080} & \val{0.859}{.000} & \val{0.000}{.000} \\
\midrule
\textit{Offline Evaluation}\\
DART & \underline{38.8} & \val{0.621}{.008} & \val{55.638}{.424} & \val{19.560}{.071} & \val{28.907}{.060} & \val{64.067}{.483} & \val{19.226}{.050} & \val{29.699}{.298} & \val{240.887}{1.955} \\
MotionStreamer & 125.7 & \val{0.159}{.006} & \val{90.093}{1.011} & \val{18.264}{.095} & \val{37.220}{.128} & \val{96.562}{1.211} & \val{16.494}{.117} & \textbf{\val{0.652}{.010}} & \textbf{\val{3.162}{.104}} \\
FloodDiffusion & 157.8 & \val{0.035}{.003} & \val{149.256}{.924} & \val{16.563}{.123} & \val{38.032}{.038} & \val{138.026}{.772} & \val{15.478}{.123} & \val{4.354}{.040} & \val{90.623}{.954} \\
CMDM & 921.0 & \textbf{\val{0.920}{.003}} & \textbf{\val{23.060}{.172}} & \textbf{\val{19.946}{.041}} & \textbf{\val{21.924}{.041}} & \val{33.424}{.265} & \val{19.191}{.052} & \val{2.789}{.025} & \val{20.612}{.380} \\
\rowcolor{lightcyan}
\methodname (w/o parallel KV cache) & \textbf{31.1} & \val{0.690}{.006} & \val{33.431}{.453} & \underline{\val{19.684}{.066}} & \val{27.039}{.085} & \underline{\val{30.922}{.699}} & \underline{\val{18.891}{.073}} & \val{1.837}{.027} & \val{14.714}{.398} \\
\rowcolor{lightcyan}
\methodname (Ours) & \textbf{31.1} & \underline{\val{0.701}{.007}} & \underline{\val{32.466}{.551}} & \val{19.639}{.070} & \underline{\val{26.822}{.101}} & \textbf{\val{28.610}{.661}} & \textbf{\val{18.802}{.030}} & \underline{\val{1.551}{.035}} & \underline{\val{12.903}{.432}} \\
\midrule
\textit{Online Evaluation}\\
DART & \underline{71.4} & \val{0.615}{.004} & \val{54.463}{.648} & \val{19.540}{.068} & \val{28.766}{.083} & \val{64.483}{.568} & \val{19.215}{.051} & \val{32.327}{.302} & \val{226.404}{1.598} \\
MotionStreamer & 1242.8 & \val{0.124}{.006} & \val{100.765}{1.103} & \val{18.868}{.092} & \val{37.730}{.088} & \val{45.330}{.907} & \val{17.647}{.087} & \val{1.917}{.041} & \val{17.498}{.151} \\
FloodDiffusion & 754.4 & \val{0.039}{.002} & \val{148.127}{1.085} & \val{16.777}{.126} & \val{38.681}{.070} & \val{134.664}{1.083} & \val{15.041}{.110} & \val{3.839}{.037} & \val{40.628}{.614} \\
CMDM & 2543.3 & \textbf{\val{0.697}{.008}} & \textbf{\val{27.282}{.153}} & \textbf{\val{19.913}{.050}} & \textbf{\val{26.241}{.072}} & \val{35.232}{.422} & \val{19.181}{.051} & \val{4.494}{.059} & \val{30.382}{.232} \\
\rowcolor{lightcyan}
\methodname (w/o parallel KV cache) & \textbf{41.0} & \val{0.683}{.008} & \val{33.841}{.395} & \val{19.670}{.071} & \val{27.132}{.068} & \underline{\val{31.208}{.345}} & \underline{\val{18.843}{.060}} & \underline{\val{1.839}{.056}} & \underline{\val{14.212}{.599}} \\
\rowcolor{lightcyan}
\methodname (Ours) & \textbf{41.0} & \underline{\val{0.696}{.008}} & \underline{\val{32.657}{.442}} & \underline{\val{19.718}{.047}} & \underline{\val{26.898}{.084}} & \textbf{\val{28.844}{.411}} & \textbf{\val{18.791}{.065}} & \textbf{\val{1.543}{.036}} & \textbf{\val{12.755}{.490}} \\
\bottomrule
\end{tabular}}
\caption{\textbf{Quantitative Results of Multi-Prompt Streaming Generation on SnapMoGen.} We evaluate sequences with at least 5 sentences.}
\label{tab:snapmogen_ge5}
\end{table*}

\item \textbf{FloodDiffusion~\cite{cai2026flooddiffusion}.}
Following the official web demo, the buffer is checked every 10\,ms, and one latent is generated whenever the buffer holds fewer than 4 frames.
FloodDiffusion denoises a sliding window of 5 latents, outputting one latent and taking in a new one each time the window slides.
The first latent for $\mathcal{P}_{i}$ can thus be output only after the 4 latents preceding it in the window are fully denoised.

\item \textbf{CMDM~\cite{yu2026causal}.}
CMDM generates motions chunk by chunk, so the buffer receives many frames at once whenever the generation of a chunk is completed.
Thus, when $\mathcal{P}_{i}$ is given, if the buffer holds enough frames to keep rendering for the duration of $\tau$, the next chunk is generated as a continuation of the latent corresponding to the last of these frames.
Otherwise, the generation continues from the latent corresponding to the last frame in the buffer.

\end{itemize}

Note that these settings depend on the generation speed and may thus vary with the hardware used.

\noindent\textbf{Sampling Procedures.}
Like our method, DART, MotionStreamer, and FloodDiffusion do not require the motion length in advance, so we use their official sampling procedures in both the offline and online evaluations.
In contrast, CMDM denoises multiple chunks simultaneously, with the denoising of each chunk beginning one step after that of the previous chunk.
Its official implementation for SnapMoGen determines the number of these chunks from the given motion length and does not support motions beyond the training length (at most 80 latents).
We follow this procedure in the offline evaluation and use autoregressive sampling beyond the training length, conditioning on the preceding latents that fit within this length.
In the online setting, the motion length is not known in advance, so we generate all chunks with the original autoregressive sampling of CMDM.
We apply the same procedures to CMDM on BABEL.

\section{Additional Experiments}
\label{sec:additional_experiments}

\begin{table}[t]
\centering
\begin{tabular}{l cc}
\toprule
 & BABEL & SnapMoGen \\
\midrule
FPS & 20 & 30 \\
Avg. Sequence Length (s) & 20.9 & 40.2 \\
Avg. Prompt Interval (s) & 2.4 & 7.0 \\
\midrule
\multicolumn{3}{l}{\textit{Freeze Ratio (\%)$\downarrow$}} \\
\midrule
DART & \underline{0.48} & \underline{0.25} \\
MotionStreamer & 87.31 & 90.07 \\
FloodDiffusion & 39.95 & 55.27 \\
CMDM & 31.76 & 41.01 \\
\rowcolor{lightcyan}
\methodname (Ours) & \textbf{0.24} & \textbf{0.17} \\
\bottomrule
\end{tabular}
\caption{\textbf{Freeze Ratio in Streaming Generation.} We report the percentage of frames for which generation cannot keep up with rendering and the previous frame is repeated. For DART and \methodname, this occurs mainly before the first frame of the sequence is generated, so their ratios are lower on SnapMoGen, whose sequences are about 1.9$\times$ longer than those of BABEL.}
\label{tab:freeze_ratio}
\end{table}
\subsection{Multi-Prompt Streaming Generation}
\label{sec:multi_prompt_streaming}
We evaluate multi-prompt streaming generation on sequences with at least 5 actions in BABEL and at least 5 sentences in SnapMoGen.
Table~\ref{tab:babel_ge5} reports the results on BABEL, where prompts switch at short intervals of about 2.4\,s. \methodname outperforms all baselines on every metric in the online evaluation, whereas they degrade considerably from offline to online because of their large latency at prompt switches (Table~\ref{tab:online_unit_time}).
Table~\ref{tab:snapmogen_ge5} reports the results on SnapMoGen, where prompts switch at longer intervals of about 7\,s. In this case, CMDM performs better on several metrics. 
However, Table~\ref{tab:freeze_ratio} shows that 41.01\% of the frames rendered by CMDM on SnapMoGen are frozen, meaning that the generation cannot keep up with the rendering and the character remains motionless for a large part of the interaction.
In contrast, \methodname keeps this ratio at 0.17\% and achieves subsequence results competitive with CMDM and the best transition quality in the online evaluation.

\begin{table*}[t]
\centering
\resizebox{\textwidth}{!}{%
\begin{tabular}{l c cccc cccc}
\toprule
\multirow{2}{*}{Method} & \multirow{2}{*}{First-Frame (ms)} & \multicolumn{4}{c}{Subsequence} & \multicolumn{4}{c}{Transition} \\
\cmidrule(lr){3-6} \cmidrule(lr){7-10}
 & & R-Top3$\uparrow$ & sFID$\downarrow$ & Div$\rightarrow$ & MM-Dist$\downarrow$ & tFID$\downarrow$ & Div$\rightarrow$ & PJ$\rightarrow$ & AUJ$\downarrow$ \\
\midrule
\multicolumn{10}{l}{\textit{BABEL}} \\
GT & -- & 0.738 & 0.000 & 9.360 & 2.720 & 0.000 & 8.365 & 0.029 & 0.000 \\
\cmidrule{1-10}
DART & \underline{42.0} & \underline{0.710} & \underline{0.439} & \underline{9.195} & \underline{3.063} & 1.710 & 7.962 & 0.437 & 1.602 \\
MotionStreamer & 131.8 & 0.674 & 0.458 & 9.072 & 3.541 & 0.862 & \underline{8.082} & \textbf{0.051} & \textbf{0.257} \\
FloodDiffusion & 165.2 & 0.667 & 0.790 & 9.124 & 3.688 & 1.026 & 8.068 & 0.119 & 1.135 \\
CMDM & 998.1 & 0.324 & 12.705 & 6.475 & 6.878 & \underline{0.423} & 7.889 & 0.272 & 1.029 \\
\rowcolor{lightcyan}
\methodname (Ours) & \textbf{31.2} & \textbf{0.753} & \textbf{0.134} & \textbf{9.288} & \textbf{2.862} & \textbf{0.342} & \textbf{8.147} & \underline{0.111} & \underline{0.764} \\
\midrule
\multicolumn{10}{l}{\textit{SnapMoGen}} \\
GT & -- & 0.987 & 0.000 & 19.753 & 15.412 & 0.000 & 18.657 & 0.991 & 0.000 \\
\cmidrule{1-10}
DART & \underline{40.3} & 0.590 & 51.476 & 19.218 & 29.465 & 64.414 & \underline{19.230} & 32.033 & 219.901 \\
MotionStreamer & 129.4 & 0.267 & 64.960 & 18.809 & 35.070 & 84.844 & 17.011 & \textbf{0.806} & \textbf{4.840} \\
FloodDiffusion & 167.4 & 0.034 & 134.378 & 16.777 & 38.579 & 139.611 & 14.919 & 3.934 & 76.898 \\
CMDM & 832.3 & \textbf{0.863} & \textbf{19.166} & \textbf{19.840} & \textbf{23.512} & \underline{33.928} & 19.309 & 3.125 & 23.449 \\
\rowcolor{lightcyan}
\methodname (Ours) & \textbf{31.8} & \underline{0.740} & \underline{24.170} & \underline{19.635} & \underline{26.365} & \textbf{23.077} & \textbf{18.897} & \underline{1.529} & \underline{10.210} \\
\bottomrule
\end{tabular}}
\caption{\textbf{Quantitative Results of Online Evaluation on an NVIDIA A100 GPU.} We report the results of a single run.}
\label{tab:online_a100}
\end{table*}
\begin{table}[t]
    \centering
    \setlength{\tabcolsep}{1pt}
    \resizebox{\columnwidth}{!}{
    \begin{tabular}{lcccc}
        \toprule
        \multirow{2}{*}{Method} & \multicolumn{2}{c}{GPU (NVIDIA A100)} & \multicolumn{2}{c}{CPU (AMD EPYC 7B13)} \\
        \cmidrule(r){2-3} \cmidrule {4-5}
         & First-Frame (ms) & FPS & First-Frame (ms) & FPS \\
        \midrule
        \multicolumn{5}{l}{\textit{BABEL}} \\
        \midrule
        DART                    & 36.3  & 208.0  & \underline{70.0} & 112.8 \\
        MotionStreamer          & 133.3 & 30.1   & 1167.8 & 3.2 \\
        FloodDiffusion          & 182.2 & 93.8   & 424.0  & 31.4 \\
        CMDM                    & 894.3 & 49.9   & 1992.2 & 20.6 \\
        ARDY$^\dagger$-H8 (10 steps)      & 79.7  & 98.3   & 393.8  & 17.7 \\
        ARDY$^\dagger$-H8 (4 steps)       & \underline{35.5} & 196.7 & 179.9 & 42.1 \\
        ARDY$^\dagger$-H40 (10 steps)     & 82.1  & \underline{467.7} & 628.8 & 62.3 \\
        ARDY$^\dagger$-H40 (4 steps)      & \underline{35.5} & \textbf{1001.6} & 247.9 & \underline{156.6} \\
        \rowcolor{lightcyan}
        \methodname (Ours)      & \textbf{35.1} & 250.4 & \textbf{36.7} & \textbf{173.3} \\
        \midrule
        \multicolumn{5}{l}{\textit{SnapMoGen}} \\
        \midrule
        DART                    & 38.8  & 216.7  & \underline{69.3} & 118.5 \\
        MotionStreamer          & 125.7 & 29.7   & 1047.2 & 3.2 \\
        FloodDiffusion          & 157.8 & 101.6  & 474.4  & 20.3 \\
        CMDM                    & 921.0 & 209.3  & 4171.8 & 48.5 \\
        ARDY$^\dagger$-H8 (10 steps)  & 81.5 & 92.3  & 422.1 & 17.1 \\
        ARDY$^\dagger$-H8 (4 steps)   & 36.0 & 212.0 & 179.3 & 41.3 \\
        ARDY$^\dagger$-H40 (10 steps) & 79.9 & \underline{458.2} & 537.9 & 67.5 \\
        ARDY$^\dagger$-H40 (4 steps)  & \underline{35.0} & \textbf{1008.9} & 268.6 & \underline{133.9} \\
        \rowcolor{lightcyan}
        \methodname (Ours)      & \textbf{31.1} & 266.4 & \textbf{42.1} & \textbf{180.6} \\
        \bottomrule
    \end{tabular}}
    \caption{\textbf{Inference Speed.} We report the first-frame latency and FPS measured offline on an NVIDIA A100 GPU and an AMD EPYC 7B13 CPU, which are used in our experiments. $^\dagger$ARDY~\cite{zhao2026autoregressive} is evaluated with its released checkpoints trained on a proprietary dataset with a different motion representation, as its training code is not available. H8 and H40 denote the number of frames generated at once (8 and 40).}
    \label{tab:speed_gpu_cpu}
\end{table}

\noindent\textbf{Effect of the Parallel KV Cache.}
Tables~\ref{tab:babel_ge5} and~\ref{tab:snapmogen_ge5} also report a variant without the additional KV cache computed in parallel as described in Sec.~\ref{sec:inference}.
We denote this variant as ``w/o parallel KV cache'', where the switch token is naively appended at every prompt change, so the decoder context retains all past prompts instead of only the previous one.
Removing the parallel KV cache degrades generation quality on most metrics on both datasets, because histories containing multiple prompt switches are not encountered during training.
These results show that our multi-prompt inference strategy improves generation quality without any additional training.

\subsection{Online Evaluation on a GPU}
\label{sec:online_eval_gpu}
Table~\ref{tab:online_a100} reports the online evaluation on an NVIDIA A100 GPU. CMDM performs better on the subsequence metrics on SnapMoGen, since the longer prompt intervals leave enough time for generation, but degrades when prompts switch frequently, as in BABEL. In contrast, \methodname achieves the best results on almost all metrics on BABEL, as well as competitive subsequence results and superior transition quality on SnapMoGen. The key strength of \methodname is that it generates high-quality motions in real time with or without a GPU, which makes it well suited to practical applications.

\subsection{Inference Speed}
\label{sec:inference_speed}
Table~\ref{tab:speed_gpu_cpu} reports the first-frame latency and FPS on an NVIDIA A100 GPU and an AMD EPYC 7B13 CPU. \methodname achieves the lowest first-frame latency in all settings. 
The H40 variants of ARDY~\cite{zhao2026autoregressive} attain higher FPS in some settings, but they generate 40 frames at once, leading to a higher first-frame latency than ours.
Since \methodname does not rely on iterative denoising, it enables real-time generation on a CPU alone.

\begin{table}[t]
\centering
\setlength{\tabcolsep}{4pt}
\resizebox{\linewidth}{!}{%
\begin{tabular}{lcccc}
\toprule
Method & R-Top3$\uparrow$ & sFID$\downarrow$ & MM-Dist$\downarrow$ & tFID$\downarrow$ \\
\midrule
GT                                   & 0.738 & 0.000 & 2.720 & 0.000 \\
\midrule
KL Weight $\beta=0.1$                          & 0.740 & 0.209 & 3.021 & 0.664 \\
KL Weight $\beta=0.5$                          & 0.767 & 0.118 & 2.766 & 0.305 \\
\rowcolor{lightcyan}
KL Weight $\beta=1$                            & \textbf{0.774} & \textbf{0.078} & \textbf{2.656} & \textbf{0.301} \\
KL Weight $\beta=2$                            & 0.722 & 0.833 & 3.228 & 2.400 \\
\bottomrule
\end{tabular}}
\caption{\textbf{Effect of the KL Weight $\beta$.}}
\label{tab:ablation_kl}
\end{table}

\subsection{Effect of the KL Weight}
\label{sec:ablation_kl_weight}
We vary the weight $\beta \in \{0.1, 0.5, 1, 2\}$ of the KL term on BABEL and report the results in Table~\ref{tab:ablation_kl}. Setting $\beta=1$ achieves the best results on all metrics: a larger $\beta$ over-regularizes the posterior, limiting the motion information in the latents, while a smaller $\beta$ leaves a gap between the posterior and the prior, causing a mismatch between the latents used in training and those sampled at inference.

\section{Additional Qualitative Results}
\label{sec:supp_video}
Please refer to the videos on our project page at \url{https://highbridge75.github.io/MotionEVAPage}, which include comparisons with baselines in online generation on 8 cores of an AMD EPYC 7B13 CPU and a demo of interactive generation.

\end{document}